\documentclass{article}
\usepackage{microtype}
\usepackage{graphicx}
\usepackage{booktabs}
\usepackage{hyperref}

\usepackage[preprint]{icml2027}
\usepackage{amsmath,amssymb,mathtools}
\usepackage{xurl}
\usepackage{longtable}
\providecommand{\doi}[1]{doi: \href{https://doi.org/#1}{\nolinkurl{#1}}}

\icmltitlerunning{ExoMend: Plug-in Residual Correction for Irregular Time Series Forecasting}
\begin{document}
\twocolumn[
\icmltitle{ExoMend: Plug-in Residual Correction for Irregular Time Series Forecasting with Exogenous Variables}
\begin{icmlauthorlist}
    \icmlauthor{Shusen Ma}{anon}
    \icmlauthor{Wanying Li}{anon}
    \icmlauthor{Yangchun Xie}{anon}
    \icmlauthor{Xudong Zuo}{anon}
    \icmlauthor{Yun-Bo Zhao}{anon}
  \end{icmlauthorlist}
  \icmlaffiliation{anon}{University of Science and Technology of China}
  \icmlcorrespondingauthor{Yun-Bo Zhao}{ybzhao@ustc.edu.cn}
\icmlkeywords{irregular time series, forecasting, exogenous variables, residual correction}
\vskip 0.3in
]
\printAffiliationsAndNotice{}

\begin{abstract}
Exogenous variables can help predict a target, but can they also help correct a forecast that already uses them? We study this question in irregular time series and propose \textbf{ExoMend}, a plug-in adapter for frozen forecasters. Its first stage predicts forecast errors from deviations between the forecast and past target values, together with recent exogenous observations. To account for irregular sampling, we group queries by the time since the last target measurement and the fraction of exogenous variables observed since then. A group-relative loss balances overall error reduction against increases in error relative to the frozen forecaster within each group. An optional second stage uses recent averages of exogenous variables to predict the first stage's out-of-fold residuals. Across seven forecasters and four datasets, ExoMend reduces test mean squared error (MSE) in all 28 pairs when averaged over five seeds. The mean reduction across pairs is 8.32\%. A correction using only the forecast and target history at inference achieves an 8.26\% average reduction.
\end{abstract}

\section{Introduction}

An hour-ahead forecast of a patient's heart rate may require extrapolating much further than one hour. The last heart rate measurement may already be several hours old, even as blood pressure readings continue to arrive. These readings could help predict the patient's heart rate. Whether they also justify revising an existing forecast depends on how much of that information the forecaster has already captured.

Existing forecasting methods offer several ways to incorporate exogenous variables. NBEATSx uses them to forecast electricity prices~\citep{nbeatsx}, TiDE encodes covariates with a multilayer perceptron~\citep{tide}, and TimeXer uses attention to relate the target to exogenous variables~\citep{timexer}. With irregular sampling, the observation schedule itself can also be informative. In clinical records, for example, missingness patterns and time gaps can carry predictive information~\citep{grud}. Latent ODEs model how a hidden state evolves between observations~\citep{latentode}, while GraFITi represents observations as edges connecting variables and time points~\citep{grafiti}.

These methods address how to form a forecast from the available observations. Once that forecast is available, \emph{which patterns in the same observations still predict its error?} For example, if a model systematically underpredicts heart rate when blood pressure rises, the change in blood pressure suggests an upward correction. A model that already accounts for this relationship may need no such adjustment. The forecast's deviation from the last observed heart rate may also predict the error on its own. Isolating the contribution of exogenous values therefore requires a comparison with a correction that already uses the forecast and the target history.

Irregular sampling also complicates how we judge a correction. A reduction in overall mean squared error (MSE) can hide a large relative increase in error on queries for which the original forecast was accurate. Giving priority to groups with high absolute error poses a different problem. The group with the largest error after correction may also have seen the largest improvement. To distinguish the difficulty of a forecast from the effect of revising it, we compare the original and corrected forecasts under similar observation conditions.

\begin{figure*}[t]
\centering
\includegraphics[width=0.8\linewidth]{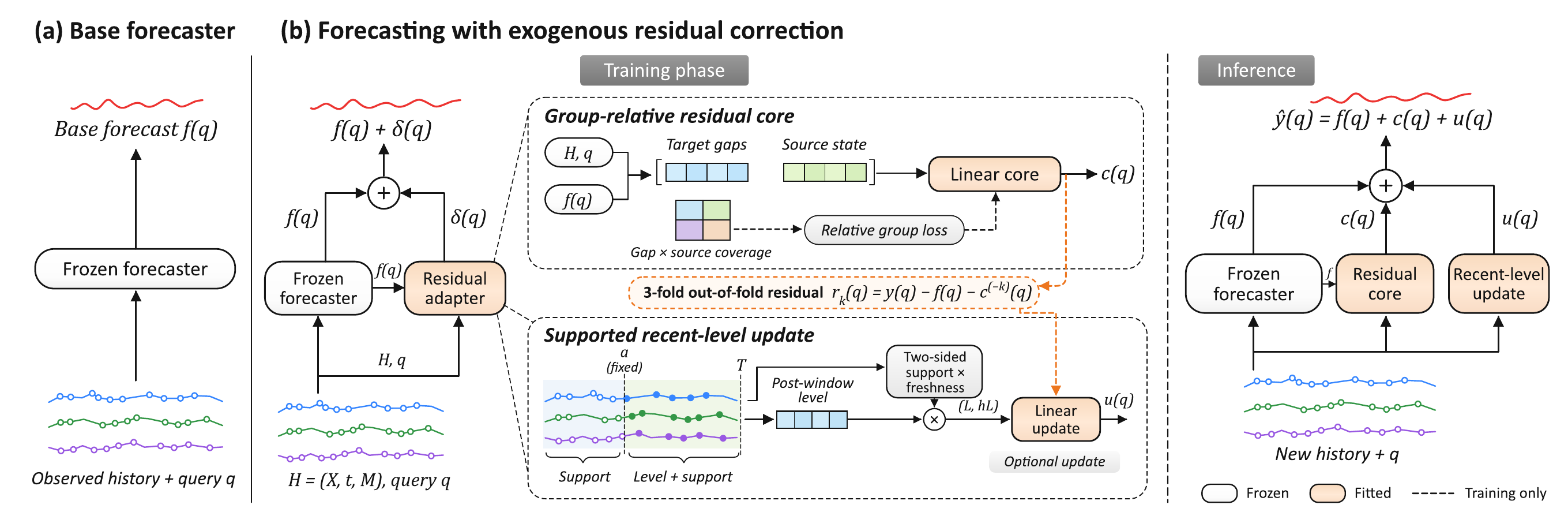}
\caption{Training and inference with ExoMend. The core \(c(q)\) corrects the frozen forecast \(f(q)\) under a group-relative loss. The orange dashed arrow carries residuals from held-out core predictions to the recent-level update \(u(q)\). At inference, the adapter applies the core fitted on all training records and adds the update if selected on validation data.}
\label{fig:framework}
\end{figure*}

We introduce \textbf{ExoMend}, a plug-in residual correction method for frozen forecasters (Figure~\ref{fig:framework}). The first stage compares the forecast with the last target value and with target averages over different time scales. It combines these differences with the latest exogenous values and their deviations from historical averages, discounting older measurements. We group queries by the elapsed time from the last target observation to the query and by the fraction of exogenous variables measured between that observation and the forecast cutoff. A group-relative loss balances average error reduction against the largest relative increases in error across groups, using the frozen forecaster's MSE in each group as the reference.

An optional second stage asks whether recent averages of exogenous variables explain errors that remain after the first correction. We train it on residuals from records held out when fitting the first stage. We split the history into two windows. For each exogenous variable, we use the average in the later window, discounting it if the latest reading is old or observations are sparse in either window. Validation determines whether to include this update for each forecaster and dataset. At inference, ExoMend needs only the original forecast, the observed history, and the query time.
Our contributions are threefold.
\begin{itemize}
    \item We develop a two-stage adapter that corrects the scalar output of both grid-based forecasters and models that operate directly on irregular observations, without retraining either type of model.
    \item We introduce a group-relative objective that evaluates corrections against the frozen forecaster under comparable observation conditions. With the groups held fixed, it yields lower test MSE than an objective based on absolute group errors in 24 of 28 comparisons.
    \item We evaluate seven forecasters on four single-target tasks over five matched seeds. ExoMend lowers mean test MSE in all 28 pairs and mean absolute error in 26, with average reductions of 8.32\% and 5.01\%, respectively. A control using only the forecast and target history at inference recovers most of the average MSE gain but increases MSE in four pairs. ExoMend improves on the frozen forecast in all four.
\end{itemize}

\section{Related Work}
\label{sec:related}

\paragraph{Forecasting with external observations.}
The measurements a forecaster can use depend on which variables are available at the forecast cutoff. Temporal Fusion Transformers distinguish historical measurements from covariates known throughout the forecast horizon \citep{tft}. TimeXer lets a target representation attend to external variables, and XLinear uses multilayer perceptrons to combine target and external histories \citep{timexer,xlinear}. The Channel Clustering Module learns which channels should share forecasting parameters based on similarities in their histories \citep{ccm}. Irregular observations also pose a timing problem. Interpolation-Prediction Networks learn a continuous interpolation for a prediction network \citep{interpolation}, GraFITi represents measurements as edges between variables and times \citep{grafiti}, and Hi-Patch aggregates observations at several time scales \citep{hipatch}. Each approach changes how the model forms its forecast. ExoMend takes the resulting forecast as input and asks which patterns in the same history still explain its errors.

\paragraph{Learning forecast corrections.}
\citet{boost} fit horizon-specific corrections to recursive autoregressive forecasts. Stacking trains a second model on held-out predictions~\citep{wolpert,breiman}. ExoMend uses a related training procedure. A core fitted on other folds corrects the frozen forecast, and its remaining error supplies the response for a second readout. The core also needs a criterion for deciding where a correction helps. Group distributionally robust optimization emphasizes groups with high losses \citep{sagawa}, and minimax excess-risk methods judge each group's loss against a group-specific reference \citep{yu}. Our reference is the error the frozen forecaster already achieves under each observation condition.

\section{Method}
\label{sec:method}

\subsection{Base forecaster and residual adapter}
A record \(H=(X,t,M)\) contains one target and \(K\) exogenous variables, which we call sources. An entry \(X_{ij}\) is observed at time \(t_i\) when \(M_{ij}=1\). We express historical times on \([0,1]\), with the observation cutoff at \(T=1\). Given \(H\) and a target query time \(q\geq T\), the frozen forecaster returns a scalar \(f(q)\). The only input from the forecast interval is the query time. ExoMend takes \(H\), \(q\), and \(f(q)\) and predicts
\begin{equation}
    \widehat y(q)= f(q)+c(q)+u(q).
    \label{eq:exo-prediction}
\end{equation}
The \emph{group-relative residual core} \(c(q)\) reads the forecast alongside the target history and the latest source measurements. The \emph{recent-level update} \(u(q)\) uses a second view of the external history to predict the residual left by \(f(q)+c(q)\). Figure~\ref{fig:framework} shows how the two corrections are fitted and combined at inference.

\subsection{Group-relative residual core}
\paragraph{Target gaps and source state.}
For each observed channel \(j\), let \(\ell_j\) be its last observation time and \(b_j\) its value at that time, averaging ties. Let \(\mu_j^{(\alpha)}\) denote the weighted mean of its observed history, with weights \(\exp[-\alpha(\ell_j-t_i)]\). A larger \(\alpha\) places more weight on the recent past. Write \(s=\ell_y\) for the last target observation time. We encode the time elapsed since that reading as \(h=1-\exp[-8(q-s)]\), and weight source \(j\) by its freshness at the query, \(\rho_j=\exp[-4(q-\ell_j)]\).

The core reads the forecast \(f(q)\) and its differences from three target levels. These are the last value \(b_y\), the recent mean \(\mu_y^{(24)}\), and the longer-term mean \(\mu_y^{(3)}\). Adding \(h\), the interaction \(h[f(q)-b_y]\), and a constant gives seven target features. Each source contributes its latest level \(\rho_j b_j\) and the deviation \(\rho_j(b_j-\mu_j^{(3)})\), with both entries set to zero for an unobserved source. We divide each of the \(7+2K\) feature columns by its root mean square on the fitting queries, flooring the divisor at \(0.12\), then clip scaled values to \([-6,6]\). The resulting vector \(z_c\) gives the linear correction \(c(q)=w^\top z_c\).

\paragraph{Relative group loss.}
Even at a fixed forecast horizon \(q-T\), queries can differ in how long the target has gone unmeasured and which sources have reported in the meantime. We group queries by the target gap \(q-s\) and the fraction of sources observed in \((s,T]\). Each quantity is split at its median over the fitting queries. Their intersection gives up to four nonempty groups.

For group \(g\), write \(p_g\) for its share of training queries, \(B_g\) for its frozen-forecast MSE, and \(R_g(w)\) for its MSE after the core correction. Let \(E_g(w)=R_g(w)-B_g\) be the change in error, \(\bar B=\sum_g p_g B_g\) the overall frozen MSE, and \(D_g=\max(B_g,0.1\bar B+10^{-8})\) the scale for the group's change. We fit \(w\) by minimizing
\begin{equation}
\begin{aligned}
 \mathcal L_c(w)={}&\tfrac12\sum_g p_g E_g(w)+\lambda_c\lVert w\rVert_2^2\\
 &+\tfrac{\bar B\tau}{2}\log\!\sum_g p_g
        \exp\!\left[\frac{E_g(w)}{\tau D_g}\right].
\end{aligned}
\label{eq:exo-group}
\end{equation}
The first term measures the change in average MSE. The log-sum-exp term, with temperature \(\tau=0.12\), emphasizes groups with the largest increases relative to their baseline error. The floor on \(D_g\) limits amplification when that baseline error is small.

\paragraph{How the loss weights a group.}
The same increase in MSE can double the error of an accurate forecast and barely change the error of a less accurate one. To see how this affects fitting, define \(\pi_g\) as the normalized weights proportional to \(p_g\exp[E_g/(\tau D_g)]\). The coefficient on \(\nabla R_g(w)\) is
\begin{equation}
 \frac{\partial\mathcal L_c}{\partial R_g}
 =\frac{p_g}{2}+\frac{\bar B}{2D_g}\pi_g .
 \label{eq:influence}
\end{equation}
Each group retains a contribution proportional to its frequency \(p_g\). The second term increases its weight as its error grows relative to its own reference. With fixed features, \(R_g(w)\) is a convex quadratic. The log-sum-exp is convex and increasing in each argument. The positive ridge penalty therefore makes the objective strictly convex, yielding a unique core fit for each \(\lambda_c\) on the grid.

\subsection{Supported recent external levels}
We split each source history at \(a\), the median last target observation time across training records. The split \(a\) is shared across the dataset. The quantity \(s\) used in the core remains specific to the record. For source \(j\), let \(I_j^-\) and \(I_j^+\) index its observations in \([0,a]\) and \((a,T]\), respectively. We compute the observation mass on either side of the split and the weighted mean in the recent window,
\begin{equation}
\begin{aligned}
 m_j^- &= \sum_{i\in I_j^-} e^{-24(a-t_i)}, \quad
 m_j^+ = \sum_{i\in I_j^+} e^{-24(\ell_j-t_i)},\\
 \mu_j^+ &= \frac{\sum_{i\in I_j^+}e^{-24(\ell_j-t_i)}X_{ij}}
                     {\max(m_j^+,10^{-8})}.
\end{aligned}
\label{eq:exo-windows}
\end{equation}
The earlier window contributes only its observation mass. The recent window supplies the level \(\mu_j^+\) as well as the observations supporting it. Source \(j\)'s feature at the query is
\begin{equation}
    L_j(q)=
    \rho_j\,(1-e^{-m_j^-})(1-e^{-m_j^+})\,\mu_j^+ .
    \label{eq:exo-level}
\end{equation}
If either window is empty, \(L_j(q)=0\). Otherwise, the two mass terms increase with observation support, and \(\rho_j\) discounts the level as the latest measurement ages. We concatenate \(L=(L_1,\ldots,L_K)\) and \(hL\), then scale and clip these columns using the core's rule with scales fitted for this readout. The resulting vector \(z_u\in\mathbb R^{2K}\) allows each source's contribution to vary with the time since the last target reading.

\paragraph{Out-of-fold residual supervision.}
The recent-level readout learns from the error that remains after core correction. We partition the training records into three folds, keeping each record's queries together. On HumanActivity, each of the three training subjects forms one fold. For a query \(i\) in fold \(k\), let \(c^{(-k)}\) be the core fitted on the other two folds, including its feature scales and group thresholds. The training response is
\begin{equation}
    r_i=y_i-f(q_i)-c^{(-k)}(q_i).
    \label{eq:exo-oof}
\end{equation}
The backbone checkpoint stays fixed across folds. Pooling the held-out residuals gives one response per training query. We fit a linear readout \(v\) with a scalar gain \(\sigma(d)\) shared across queries, where \(\sigma\) is the logistic function. For \(N\) training queries and \(\overline{r^2}=N^{-1}\sum_i r_i^2\), we minimize
\begin{equation}
 \begin{aligned}
 \mathcal L_u(v,d)={}&\frac{1}{N}\sum_i \big[r_i-\sigma(d)v^\top z_{u,i}\big]^2\\
 &+\lambda_u\lVert v\rVert_2^2
 +0.01\max(\overline{r^2},10^{-12})d^2 .
\end{aligned}
 \label{eq:exo-branch}
\end{equation}
We alternate ridge regression~\citep{ridge} for \(v\) with damped Gauss--Newton updates for \(d\), then fold the fitted gain into the coefficients used at inference.

\paragraph{Inference.}
The deployed core uses all training records. Within each forecaster--dataset pair, we first choose \(\lambda_c\) from \(\{0.01,0.1,1\}\) by mean validation MSE across the five seeds. With the core fixed, we evaluate \(\lambda_u\) on the same grid along with the option \(u(q)=0\). We choose the lowest mean validation MSE, disabling the update when it ties with the best active setting. The five seeds share these choices and retain their own fitted coefficients. At a new query, we evaluate the core and, when selected, the recent-level readout, then add the corrections to \(f(q)\) as in Eq.~\eqref{eq:exo-prediction}.

\section{Experiments}
\label{sec:experiments}

\subsection{Benchmark and evaluation protocol}
We designate one target in each of the four datasets studied by \citet{apn}. At the history cutoff, each model receives the observed target and external values, their timestamps and masks, and the requested target times. The query times are its only future inputs. We retain windows that contain at least one target observation on each side of the cutoff, yielding one to three measured targets to forecast per window. Table~\ref{tab:data} identifies the targets and the number of windows in each split.

\begin{table*}[t]
\centering
\caption{Single-target forecasting tasks. Split sizes count windows retained after checking for target observations in both the history and forecast interval. The last column counts the target queries scored at test time.}
\label{tab:data}
\small
\begin{tabular}{@{}llrrrrr@{}}
\toprule
Dataset & Target & Exogenous channels & Train & Validation & Test & Test queries\\
\midrule
PhysioNet P12 & Heart rate & 35 & 9,479 & 1,058 & 1,171 & 3,425\\
MIMIC-III & Measurement code 5 & 95 & 6,426 & 754 & 777 & 1,087\\
HumanActivity & Chest-tag $z$ coordinate & 11 & 721 & 257 & 354 & 632\\
USHCN & Daily maximum temperature & 4 & 479 & 53 & 57 & 71\\
\bottomrule
\end{tabular}
\end{table*}

For PhysioNet P12 we use a corrected hourly forecasting release derived from the 2012 ICU challenge~\citep{physionet}. Hours 0--35 form the history. Among the first three retained hourly bins in hours 36--47, we score those with a measured heart rate. We use disjoint admissions for the splits drawn from MIMIC-III~\citep{johnson2016mimic}. We identify the target by its processed-data identifier, \texttt{LABEL\_CODE=5}. HumanActivity records coordinates from body-worn tags~\citep{human}. We train on subjects A--C, validate on D, and test on E. For USHCN, we split the irregular weather series from \citet{debrouwer2019gruode} by station. MIMIC-III and USHCN retain their supplied short-horizon query windows. We standardize each channel using the mean and population standard deviation of its observed training-history values.

\paragraph{Forecasters and fitting.}
We evaluate TimeXer and XLinear, which forecast with exogenous inputs~\citep{timexer,xlinear}, and five models for irregular observations, namely ASTGI, GraFITi, Hi-Patch, HyperIMTS, and TimeCHEAT~\citep{grafiti,hipatch,hyperimts,timecheat,astgi}. We use the authors' dataset-specific configurations where available and their forecasting templates elsewhere. All models receive the same splits, histories, and target labels. Grid-based forecasters map histories to a grid and outputs back to the original query times. We train each forecaster for up to 50 epochs with an early-stopping patience of 10 and retain the checkpoint with the lowest validation MSE. Each paired comparison uses that checkpoint for both the original and adapted forecasts. Earlier test comparisons on these splits informed the choice of recent levels over level differences. For each variant reported here, we fit the readouts on the training records and use validation MSE to select the penalties and decide whether to enable the update (Section~\ref{sec:method}).

\paragraph{Metrics.}
Our primary metric is mean squared error (MSE), and our secondary metric is mean absolute error (MAE). Both weight observed target queries equally. We assess variation across training seeds and sampled test records separately~\citep{benchvariance}. We report the mean and sample standard deviation across five seeds (2024, 2025, 2026, 2027, and 2028) for each forecaster--dataset pair. For a metric \(E\), the gain for a pair is \(100(1-\bar E_{\rm ExoMend}/\bar E_{\rm reference})\), where the bars denote means across the five seeds. We average these percentage reductions over the seven forecasters within each dataset and over all 28 pairs for the overall result. Each pair has equal weight in its respective average.

\subsection{Forecast accuracy}
ExoMend lowers five-seed mean test MSE in all 28 forecaster--dataset pairs and MAE in 26. The average reductions over all pairs are 8.32\% for MSE and 5.01\% for MAE. The MSEs in Table~\ref{tab:mse} put the percentage gains in context. On MIMIC-III, TimeXer improves from 0.54032 to 0.41282 (23.60\%), while GraFITi improves from 0.30848 to 0.30622 (0.73\%). GraFITi remains the more accurate of the two on this task. MAE increases in two pairs, by 0.09\% for XLinear on P12 and 0.16\% for HyperIMTS on HumanActivity. Table~\ref{tab:mae} reports MAE for every pair.

\begin{table*}[t]
\centering
\caption{Test MSE before and after fitting ExoMend to the same frozen checkpoint. Entries give means $\pm$ sample standard deviations across seeds 2024--2028. Gain is the percentage reduction in the five-seed mean. Each dataset average weights its seven forecasters equally.}
\label{tab:mse}
\begingroup
\small
\setlength{\tabcolsep}{3.8pt}
\renewcommand{\arraystretch}{1.03}
\begin{tabular}{@{}lrrr@{\hspace{1.5em}}rrr@{}}
\toprule
 & \multicolumn{3}{c}{\textbf{PhysioNet P12}} & \multicolumn{3}{c}{\textbf{MIMIC-III}} \\
\cmidrule(lr){2-4}\cmidrule(l){5-7}
Forecaster & Frozen & + ExoMend & Gain (\%) & Frozen & + ExoMend & Gain (\%) \\
\midrule
ASTGI & $0.21840 \,\pm\, 0.00179$ & $0.21731 \,\pm\, 0.00086$ & 0.50 & $0.35097 \,\pm\, 0.02917$ & $0.32492 \,\pm\, 0.00903$ & 7.42 \\
GraFITi & $0.21966 \,\pm\, 0.00290$ & $0.21831 \,\pm\, 0.00140$ & 0.62 & $0.30848 \,\pm\, 0.00373$ & $0.30622 \,\pm\, 0.00222$ & 0.73 \\
Hi-Patch & $0.22336 \,\pm\, 0.00126$ & $0.22187 \,\pm\, 0.00333$ & 0.67 & $0.31764 \,\pm\, 0.00323$ & $0.31632 \,\pm\, 0.00339$ & 0.42 \\
HyperIMTS & $0.22191 \,\pm\, 0.00186$ & $0.21993 \,\pm\, 0.00183$ & 0.89 & $0.31702 \,\pm\, 0.00601$ & $0.31632 \,\pm\, 0.00684$ & 0.22 \\
TimeCHEAT & $0.22788 \,\pm\, 0.00422$ & $0.21899 \,\pm\, 0.00210$ & 3.90 & $0.37051 \,\pm\, 0.00864$ & $0.33829 \,\pm\, 0.00934$ & 8.70 \\
TimeXer & $0.25346 \,\pm\, 0.00085$ & $0.22452 \,\pm\, 0.00064$ & 11.42 & $0.54032 \,\pm\, 0.01252$ & $0.41282 \,\pm\, 0.00700$ & 23.60 \\
XLinear & $0.22255 \,\pm\, 0.00061$ & $0.22033 \,\pm\, 0.00068$ & 1.00 & $0.53428 \,\pm\, 0.00517$ & $0.41408 \,\pm\, 0.00580$ & 22.50 \\
\addlinespace[2pt]
Average gain &  &  & 2.71 &  &  & 9.08 \\
\midrule
 & \multicolumn{3}{c}{\textbf{HumanActivity}} & \multicolumn{3}{c}{\textbf{USHCN}} \\
\cmidrule(lr){2-4}\cmidrule(l){5-7}
Forecaster & Frozen & + ExoMend & Gain (\%) & Frozen & + ExoMend & Gain (\%) \\
\midrule
ASTGI & $0.38623 \,\pm\, 0.39559$ & $0.20514 \,\pm\, 0.02181$ & 46.89 & $0.24150 \,\pm\, 0.00581$ & $0.23043 \,\pm\, 0.00396$ & 4.58 \\
GraFITi & $0.18688 \,\pm\, 0.00768$ & $0.18584 \,\pm\, 0.00827$ & 0.56 & $0.25319 \,\pm\, 0.00293$ & $0.24275 \,\pm\, 0.00410$ & 4.12 \\
Hi-Patch & $0.20713 \,\pm\, 0.00654$ & $0.20280 \,\pm\, 0.00358$ & 2.09 & $0.23332 \,\pm\, 0.01452$ & $0.22315 \,\pm\, 0.01584$ & 4.36 \\
HyperIMTS & $0.17883 \,\pm\, 0.00523$ & $0.17874 \,\pm\, 0.00580$ & 0.05 & $0.25502 \,\pm\, 0.00463$ & $0.24521 \,\pm\, 0.00374$ & 3.84 \\
TimeCHEAT & $0.33519 \,\pm\, 0.06437$ & $0.23547 \,\pm\, 0.03415$ & 29.75 & $0.36563 \,\pm\, 0.12821$ & $0.28145 \,\pm\, 0.05344$ & 23.02 \\
TimeXer & $0.25447 \,\pm\, 0.00599$ & $0.22734 \,\pm\, 0.00581$ & 10.66 & $0.26695 \,\pm\, 0.01848$ & $0.25810 \,\pm\, 0.02606$ & 3.31 \\
XLinear & $0.22696 \,\pm\, 0.00118$ & $0.21577 \,\pm\, 0.00121$ & 4.93 & $0.29064 \,\pm\, 0.02085$ & $0.25496 \,\pm\, 0.00659$ & 12.28 \\
\addlinespace[2pt]
Average gain &  &  & 13.56 &  &  & 7.93 \\
\bottomrule
\end{tabular}
\endgroup
\end{table*}

\begin{figure}[t]
\centering
\includegraphics[width=0.8\columnwidth]{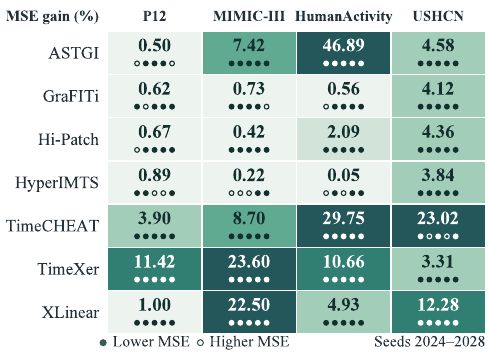}
\caption{Test MSE reduction (\%) relative to the frozen forecaster. Numbers compare five-seed means. Circles indicate the individual seeds from 2024 to 2028, left to right. A filled circle marks lower test MSE with ExoMend.}
\label{fig:gains}
\end{figure}

\paragraph{Variation across seeds and test records.}
Figure~\ref{fig:gains} shows how often the gain repeats across training runs. ExoMend lowers test MSE in 125 of 140 matched runs and for all five seeds in 19 of 28 pairs. ASTGI on HumanActivity has the largest five-seed gain (46.89\%). One high-error run accounts for much of it. At seed 2024, MSE falls from 1.09351 to 0.23863. Each of the other four seeds also improves, with a 6.04\% reduction in their mean MSE. For HyperIMTS on MIMIC-III, the five-seed gain is 0.22\% and only two of the five seeds improve.

We average the paired squared-error difference over seeds at each query. For bootstrap inference~\citep{efron}, we resample whole records 10,000 times per dataset, retaining all their queries with equal weight. For 11 of 28 pairs, the 95\% paired bootstrap confidence interval for adapted minus frozen MSE lies below zero. The other 17 intervals include zero. Table~\ref{tab:records} reports these counts alongside seed wins by dataset. We use percentile endpoints for each pair, conditional on the five fitted runs. HumanActivity has one test subject, and USHCN has 71 test queries.

\subsection{Does correction still help a strong forecaster?}
Can ExoMend help the forecaster a practitioner would choose on validation data? On each dataset we select the frozen model with the lowest validation MSE and compare its test forecasts before and after correction (Table~\ref{tab:validation-rank}). ASTGI ranks first on P12 and GraFITi on the other three datasets. Correction lowers test MSE for all four selected forecasters. The reduction is 4.12\% for GraFITi on USHCN and below 1\% on each of the other three tasks.

\begin{table}[t]
\centering
\caption{Test MSE reduction (\%) by validation rank of the frozen forecaster. Rank~1 identifies the forecaster with the lowest validation MSE before adaptation. The last two columns give mean test gains within each rank range.}
\label{tab:validation-rank}
\small
\begin{tabular}{@{}llrrr@{}}
\toprule
Dataset & First & Rank 1 & 1--3 & 4--7\\
\midrule
P12 & ASTGI & 0.50 & 0.72 & 4.21\\
MIMIC-III & GraFITi & 0.73 & 0.46 & 15.55\\
HumanActivity & GraFITi & 0.56 & 0.90 & 23.06\\
USHCN & GraFITi & 4.12 & 4.18 & 10.74\\
\bottomrule
\end{tabular}
\end{table}

The four lower-ranked forecasters gain more on average than the top three on every dataset. On HumanActivity the corresponding averages are 0.90\% for ranks 1--3 and 23.06\% for ranks 4--7. On each dataset, the first-ranked forecaster gains less than the seven-model average.

\subsection{Forecast accuracy and agreement across seeds}
A lower MSE can come from a better average forecast or closer agreement across runs. We quantify each contribution at the same test queries. Let \(p_{is}\) be the prediction at query \(i\) from seed \(s\), and let \(\bar p_i\) be the average prediction for that query across \(S=5\) seeds. The squared-error decomposition of \citet{ensemble} gives
\begin{equation}
\frac{1}{S}\sum_s(p_{is}-y_i)^2
=(\bar p_i-y_i)^2+\frac{1}{S}\sum_s(p_{is}-\bar p_i)^2 .
\label{eq:seed-components}
\end{equation}
The two terms measure the error of the mean forecast and the dispersion around that mean. After averaging each term over test queries, we divide its reduction by the frozen forecaster's five-seed MSE to express both contributions in percentage points.

\begin{table}[t]
\centering
\caption{Decomposition of the average MSE reduction, in percentage points of frozen MSE. Each row averages the two components across forecasters. Rounding can make their displayed sum differ from the total.}
\label{tab:seed-components}
\small
\begin{tabular}{@{}lrrr@{}}
\toprule
Dataset & Mean forecast & Seed variation & Total\\
\midrule
P12 & 2.24 & 0.48 & 2.71\\
MIMIC-III & 8.15 & 0.93 & 9.08\\
HumanActivity & 6.43 & 7.13 & 13.56\\
USHCN & 5.82 & 2.11 & 7.93\\
\midrule
All pairs & 5.66 & 2.66 & 8.32\\
\bottomrule
\end{tabular}
\end{table}

The mean forecast improves in 27 of 28 pairs, and variation across seeds falls in 25. Of the overall 8.32\% MSE reduction, 5.66 percentage points come from a more accurate mean forecast (Table~\ref{tab:seed-components}). HumanActivity is the one dataset where reduced variation explains more than half the gain. For ASTGI on HumanActivity, 38.15 of the 46.89 percentage points come from reduced variation and 8.73 from the mean forecast. On MIMIC-III, however, the mean forecast accounts for 8.15 of the 9.08 percentage points averaged across forecasters.

\subsection{Ablation study}
For each ablation we change one component of ExoMend and select that variant's settings on the same validation grid (Table~\ref{tab:ablation}). The core alone reduces MSE in all 28 pairs, by 8.07\% on average relative to the frozen forecaster. Validation enables the recent-level update for all seven forecasters on MIMIC-III and six on USHCN. It improves on the core in 12 of these 13 pairs. For TimeCHEAT on USHCN, test MSE rises from 0.28130 to 0.28145. The update's mean reduction relative to the core is 0.568\% across the 13 enabled pairs and 0.264\% across all 28. The full and core-only forecasts coincide in the 15 pairs where validation disables the update. All 28 paired record-bootstrap intervals for full minus core MSE include zero.

\begin{table*}[t]
\centering
\caption{Matched ablations of ExoMend. W/T/L counts pairs where the full model has lower, tied, or higher five-seed mean test error than the listed variant. Absolute differences up to $10^{-10}$ count as ties. Average gain is the mean percentage reduction relative to the variant across all 28 pairs.}
\label{tab:ablation}
\begingroup
\small
\setlength{\tabcolsep}{6pt}
\begin{tabular}{@{}lrrrr@{}}
\toprule
 & \multicolumn{2}{c}{MSE} & \multicolumn{2}{c}{MAE} \\
\cmidrule(lr){2-3}\cmidrule(l){4-5}
Change to ExoMend & W/T/L & Average gain (\%) & W/T/L & Average gain (\%) \\
\midrule
Remove the recent-level update & 12/15/1 & 0.2638 & 9/15/4 & 0.0622 \\
Use the post-minus-pre level difference & 8/14/6 & 0.0172 & 8/14/6 & 0.0570 \\
Remove two-sided observation support & 10/15/3 & 0.1151 & 11/15/2 & 0.1418 \\
Use smooth absolute group risk & 24/0/4 & 0.9032 & 21/0/7 & 0.5937 \\
\bottomrule
\end{tabular}
\endgroup
\end{table*}

Removing the two-sided weights changes MSE in 13 pairs. The full update performs better in ten. A separate ablation replaces the recent level with the difference between the recent and earlier levels. Among the 14 pairs whose MSE changes, the recent level gives a lower MSE in eight and a higher MSE in six. The choice of level representation has a less consistent effect than the support weights.

We next hold the grouping fixed and change how the loss compares groups. Replacing smooth absolute group risk with the relative loss reduces five-seed mean test MSE in 24 of 28 pairs, by 0.903\% on average. We also compute each seed's largest relative excess MSE across nonempty test groups. We form the test groups using the training thresholds and evaluate their excess MSE and denominator \(D_g\) on test queries, using overall frozen test MSE for the denominator floor. The relative loss lowers this worst-group measure in 20 of 28 pairs, with an average decrease of 0.823 percentage points over all 28.

\subsection{What do external values add to the adapter?}
All seven frozen forecasters already receive the external history. To measure what the adapter gains by reading external values directly, we fit two restricted readouts on the same frozen forecasts. The first uses the scaled and clipped forecast and a constant. The second uses all seven target features in Section~\ref{sec:method}, including the differences between the forecast and past target levels. Both retain the original feature scaling, group-relative loss, and coverage groups derived from source timestamps. At inference, each restricted readout uses only its forecast or target features. We fit each readout at all three penalties and select one penalty per forecaster and dataset by five-seed validation MSE.

\begin{table}[t]
\centering
\caption{Average test MSE reduction (\%) relative to the frozen forecast as the adapter gains access to target history and external values. The last row counts forecaster--dataset pairs with lower MSE than the frozen model.}
\label{tab:readout-inputs}
\small
\begin{tabular}{@{}lrrr@{}}
\toprule
Dataset & Forecast only & Target history & ExoMend\\
\midrule
P12           & 0.47 & 2.94 & 2.71\\
MIMIC-III     & 6.30 & 8.82 & 9.08\\
HumanActivity & 0.89 & 12.82 & 13.56\\
USHCN         & 1.27 & 8.47 & 7.93\\
\midrule
Average gain  & 2.23 & 8.26 & 8.32\\
Pairs improved & 24/28 & 24/28 & 28/28\\
\bottomrule
\end{tabular}
\end{table}

Target history recovers most of the average gain over the frozen forecast (Table~\ref{tab:readout-inputs}). In direct comparisons, ExoMend improves on the forecast-only readout in 25 of 28 pairs and on the target-history readout in 13 of 28. Its mean MSE reduction relative to the latter is 0.12\%. The full adapter improves on target history for six of seven forecasters on HumanActivity and five on MIMIC-III. On P12 and USHCN it improves on one forecaster each. The target-history readout raises MSE above the frozen forecast in four pairs. ExoMend lowers MSE relative to the frozen forecast in all four. Appendix~\ref{app:restricted} gives absolute errors for the individual controls.

\subsection{Which observation histories benefit?}
\label{sec:histories}
The loss groups queries by time since the last target reading and by the fraction of external channels observed since that reading. Do these conditions also distinguish where correction helps at test time? We apply both training thresholds to the test queries. Within each resulting group, we compute the percentage reduction in five-seed mean MSE for each forecaster and average the seven reductions (Table~\ref{tab:histories}). Appendix~\ref{app:histories-ci} reports the corresponding paired bootstrap confidence intervals.

\begin{table}[t]
\centering
\caption{Test MSE reduction (\%) by time since the last target and coverage of external channels. Short gaps and low coverage are at or below their respective training medians. P12 has no short-gap, high-coverage test queries.}
\label{tab:histories}
\small
\begin{tabular}{@{}lrr@{}}
\toprule
Gap / coverage & Queries & Avg.\ gain (\%)\\
\midrule
\addlinespace[2pt]\multicolumn{3}{@{}l}{\textbf{P12}}\\*
Short / low & 2,075 & 2.73\\
Long / low & 1,271 & 2.39\\
Long / high & 79 & 4.46\\
\addlinespace[2pt]\multicolumn{3}{@{}l}{\textbf{MIMIC-III}}\\*
Short / low & 407 & 8.36\\
Long / low & 219 & 9.36\\
Short / high & 149 & 4.69\\
Long / high & 312 & 12.26\\
\addlinespace[2pt]\multicolumn{3}{@{}l}{\textbf{HumanActivity}}\\*
Short / low & 195 & 9.10\\
Long / low & 112 & 9.08\\
Short / high & 137 & 21.85\\
Long / high & 188 & 15.21\\
\addlinespace[2pt]\multicolumn{3}{@{}l}{\textbf{USHCN}}\\*
Short / low & 36 & 2.79\\
Long / low & 8 & 17.76\\
Short / high & 7 & 13.05\\
Long / high & 20 & 8.07\\
\bottomrule
\end{tabular}
\end{table}

\begin{figure*}[t]
\centering
\includegraphics[width=0.8\linewidth]{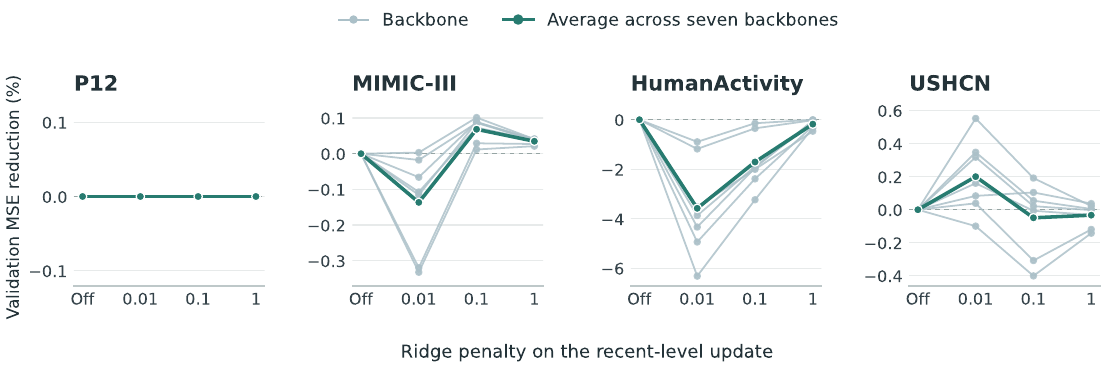}
\caption{Validation MSE gain from enabling the recent-level update at each ridge penalty. Gray curves compare each forecaster's five-seed mean MSE with that of its own core. The green curve gives the mean of the seven percentage gains. Positive values favor the update. Vertical scales differ by dataset.}
\label{fig:sensitivity}
\end{figure*}

The average gain is positive in all 15 nonempty groups. Across individual forecasters, 90 of 105 group comparisons favor ExoMend. On MIMIC-III, the association between coverage and gain depends on the target gap. With a short gap, gain falls from 8.36\% at low coverage to 4.69\% at high coverage. With a long gap, it rises from 9.36\% to 12.26\%. Coverage alone gives an incomplete account of the improvement on this dataset.

On HumanActivity, all seven forecasters improve in both high-coverage groups. These gains come from the core, which reads external state even though validation disables the recent-level update for all seven forecasters. USHCN illustrates the sampling uncertainty in a small group. Its long-gap, low-coverage estimate of 17.76\% comes from only eight queries in seven windows. 

\subsection{Sensitivity to regularization}
We select the core penalty \(\lambda_c\), then hold the core fixed and compare settings for \(\lambda_u\), including the option to disable the update. Table~\ref{tab:selected-penalties} lists both selections for each pair. All 28 core penalties and 21 of 28 update settings give unique minima on the five-seed validation grid. Figure~\ref{fig:sensitivity} measures validation MSE gain from enabling the update relative to the same core with the update disabled. On P12, the split occurs at the final historical hourly bin ($a\simeq35/36$). The empty recent window makes every update setting reproduce the core prediction at every seed, so the tie rule disables all seven updates. On HumanActivity all seven forecasters strictly prefer disabling the update. Increasing \(\lambda_u\) from 0.01 to 1 reduces the mean cost of enabling it from 3.58\% to 0.18\%.

On MIMIC-III, six forecasters select \(\lambda_u=0.1\), where the mean validation gain peaks ($+0.068$\%). On USHCN, five select \(0.01\), also the peak of the mean curve ($+0.200$\%). The selected core penalties follow a different pattern (Table~\ref{tab:core-sensitivity}). On both P12 and USHCN, five of seven forecasters select \(\lambda_c=0.01\), while six select \(1\) on HumanActivity. On MIMIC-III, fixing the core penalty at \(0.1\) gives the smallest average excess validation MSE across forecasters, yet only two select this setting individually. Appendix~\ref{app:penalties} traces these differences to the individual validation curves.

\paragraph{Stability across initializations.}
We repeat penalty selection with each seed's validation scores omitted in turn, holding the original core fixed during update selection. Across 140 omissions, the four remaining seeds select the original core penalty 132 times and the original update setting 130 times. All penalties tie for the P12 update. Elsewhere, the four-seed update choice agrees with the five-seed choice in 35/35 omissions on MIMIC-III, 31/35 on HumanActivity, and 29/35 on USHCN. We then evaluate the four-seed selection on the omitted seed's validation predictions. Relative to that seed's own best setting, its validation MSE rises by 0.44\% on average for the core and 0.05\% for the update. The validation records stay fixed throughout.

\subsection{Sensitivity to the test records and training seeds}

To account for test windows shared across forecasters, we draw 10,000 bootstrap samples of whole records per dataset. All forecasters and seeds share each draw and retain all queries in the sampled records. We recompute the seven forecaster-specific percentage reductions and take their mean.

\begin{table}[t]
\centering
\caption{Average test error reduction (\%) across seven forecasters, with pointwise 95\% intervals from resampling whole test records. The intervals condition on the five fitted runs per forecaster.}
\label{tab:suite-bootstrap}
\small
\begin{tabular}{@{}lrr@{}}
\toprule
Dataset & MSE gain & MAE gain\\
\midrule
P12 & 2.71 [1.62, 3.75] & 1.35 [0.74, 1.95]\\
MIMIC-III & 9.08 [6.37, 11.94] & 5.18 [3.61, 6.69]\\
HumanActivity & 13.56 [8.62, 18.75] & 9.74 [7.72, 11.80]\\
USHCN & 7.93 [3.00, 12.28] & 3.78 [0.75, 6.62]\\
\bottomrule
\end{tabular}
\end{table}

The interval for the seven-forecaster average lies above zero for both metrics on every dataset (Table~\ref{tab:suite-bootstrap}). On USHCN, which has 57 test records, the MSE interval extends from 3.00\% to 12.28\%. On HumanActivity, resampling measures variation among windows of the one held-out subject. Individual forecasters can gain substantially less than this dataset average.

Finally, we omit one training seed at a time and recompute all 28 paired gains from the four remaining seeds, holding the original validation choices fixed. Depending on the omitted seed, average MSE gain ranges from 6.88\% to 8.70\%, with 27 or 28 pairs improving. We also remove the largest-gain pair, ASTGI on HumanActivity, from the five-seed summary. Average reductions across the other 27 pairs are 6.89\% for MSE and 4.04\% for MAE.

\paragraph{Deployment check.}
The selected readouts require 77 coefficients on P12, 387 on MIMIC-III, 29 on HumanActivity, and 15 or 23 on USHCN, depending on update activation. Across 4,480 query predictions from the 140 fitted adapters, the exported readouts matched the evaluation implementation to within \(4.45\times10^{-16}\).

\section{Conclusion}
ExoMend learns which errors of a frozen forecaster are predictable from the history it has already seen. A readout of the forecast and target history recovers most of the average gain. The experiments also distinguish two ways that external measurements can help. On HumanActivity, giving the adapter direct access to external values helped six of seven forecasters, all through the core. On MIMIC-III, all seven forecasters benefited from a further update using recent external levels. P12 points to a remaining design choice. Its shared time boundary left the recent window empty. Choosing that boundary from each record's observation times would let us test on new records whether recent readings can improve heart rate forecasts.

\clearpage
\section*{AI Use Statement}
We used an artificial intelligence (AI) assistant, OpenAI Codex, to help revise the paper and improve the code. All AI-assisted outputs were reviewed and verified by the authors, who take full responsibility for the content of this paper.

\section*{Impact Statement}
This work aims to advance irregular time series forecasting by introducing a general framework for correcting the predictions of existing forecasters without retraining them. The proposed method has the potential to improve forecasting accuracy in various applications, including healthcare, environmental monitoring, and human activity analysis. However, its reliance on observation patterns and exogenous variables may introduce biases when measurement practices or data availability differ across populations and environments. In particular, improvements in average forecasting accuracy may not translate into consistent benefits for all subgroups. Therefore, deployment in high-stakes applications should be preceded by careful validation across diverse observation conditions and populations, together with appropriate human oversight.

\bibliography{example_paper}

@inproceedings{timexer,
  author    = {Wang, Yuxuan and Wu, Haixu and Dong, Jiaxiang and Qin, Guo and Zhang, Haoran and Liu, Yong and Qiu, Yunzhong and Wang, Jianmin and Long, Mingsheng},
  title     = {{TimeXer}: Empowering Transformers for Time Series Forecasting with Exogenous Variables},
  booktitle = {Advances in Neural Information Processing Systems},
  volume    = {37},
  pages     = {469--498},
  doi       = {10.52202/079017-0015},
  year      = {2024},
}

@inproceedings{xlinear,
  author    = {Chen, Xinyang and Jin, Huidong and Huang, Yu and Feng, Zaiwen},
  title     = {{XLinear}: A Lightweight and Accurate {MLP}-Based Model for Long-Term Time Series Forecasting with Exogenous Inputs},
  booktitle = {Proceedings of the AAAI Conference on Artificial Intelligence},
  volume    = {40},
  pages     = {20325--20335},
  doi       = {10.1609/aaai.v40i24.39121},
  year      = {2026},
}

@inproceedings{grafiti,
  author    = {Yalavarthi, Vijaya Krishna and Madhusudhanan, Kiran and Scholz, Randolf and Ahmed, Nourhan and Burchert, Johannes and Jawed, Shayan and Born, Stefan and Schmidt-Thieme, Lars},
  title     = {{GraFITi}: Graphs for Forecasting Irregularly Sampled Time Series},
  booktitle = {Proceedings of the AAAI Conference on Artificial Intelligence},
  volume    = {38},
  pages     = {16255--16263},
  year      = {2024},
  doi       = {10.1609/aaai.v38i15.29560},
}

@inproceedings{hipatch,
  author    = {Luo, Yicheng and Zhang, Bowen and Liu, Zhen and Ma, Qianli},
  title     = {{Hi-Patch}: Hierarchical Patch {GNN} for Irregular Multivariate Time Series},
  booktitle = {Proceedings of the 42nd International Conference on Machine Learning},
  volume    = {267},
  series    = {PMLR},
  pages     = {41494--41519},
  year      = {2025},
  url       = {https://proceedings.mlr.press/v267/luo25r.html}
}

@inproceedings{hyperimts,
  author    = {Li, Boyuan and Luo, Yicheng and Liu, Zhen and Zheng, Junhao and Lv, Jianming and Ma, Qianli},
  title     = {{HyperIMTS}: Hypergraph Neural Network for Irregular Multivariate Time Series Forecasting},
  booktitle = {Proceedings of the 42nd International Conference on Machine Learning},
  volume    = {267},
  series    = {PMLR},
  pages     = {35502--35518},
  year      = {2025},
  url       = {https://proceedings.mlr.press/v267/li25bl.html}
}

@inproceedings{boost,
  author    = {Ben Taieb, Souhaib and Hyndman, Rob J.},
  title     = {Boosting Multi-Step Autoregressive Forecasts},
  booktitle = {Proceedings of the 31st International Conference on Machine Learning},
  volume    = {32},
  series    = {PMLR},
  pages     = {109--117},
  year      = {2014},
  url       = {https://proceedings.mlr.press/v32/taieb14.html}
}

@article{breiman,
  author    = {Breiman, Leo},
  title     = {Stacked Regressions},
  journal   = {Machine Learning},
  volume    = {24},
  pages     = {49--64},
  year      = {1996},
  doi       = {10.1023/A:1018046112532},
}

@inproceedings{yu,
  author    = {Yu, Dingzhi and Cai, Yunuo and Jiang, Wei and Zhang, Lijun},
  title     = {Efficient Algorithms for Empirical Group Distributionally Robust Optimization and Beyond},
  booktitle = {Proceedings of the 41st International Conference on Machine Learning},
  volume    = {235},
  series    = {PMLR},
  pages     = {57384--57414},
  year      = {2024},
  url       = {https://proceedings.mlr.press/v235/yu24a.html}
}

@inproceedings{apn,
  author    = {Liu, Xvyuan and Qiu, Xiangfei and Wu, Xingjian and Li, Zhengyu and Guo, Chenjuan and Hu, Jilin and Yang, Bin},
  title     = {Rethinking Irregular Time Series Forecasting: A Simple Yet Effective Baseline},
  booktitle = {Proceedings of the AAAI Conference on Artificial Intelligence},
  volume    = {40},
  pages     = {23873--23881},
  year      = {2026},
  doi       = {10.1609/aaai.v40i28.39563},
}

@inproceedings{physionet,
  author    = {Silva, Ikaro and Moody, George and Scott, Daniel J. and Celi, Leo A. and Mark, Roger G.},
  title     = {Predicting In-Hospital Mortality of {ICU} Patients: The {PhysioNet}/Computing in Cardiology Challenge 2012},
  booktitle = {Computing in Cardiology},
  volume    = {39},
  pages     = {245--248},
  year      = {2012},
  url       = {https://pmc.ncbi.nlm.nih.gov/articles/PMC3965265/}
}

@misc{human,
  author       = {Vidulin, Vedrana and Lu{\v s}trek, Mitja and Kalu{\v z}a, Bo{\v s}tjan and Piltaver, Rok and Krivec, Jana},
  title        = {Localization Data for Person Activity},
  howpublished = {UCI Machine Learning Repository},
  year         = {2010},
  doi          = {10.24432/C57G8X},
}

@inproceedings{astgi,
  author    = {Liu, Xvyuan and Qiu, Xiangfei and Cheng, Hanyin and Wu, Xingjian and Guo, Chenjuan and Yang, Bin and Hu, Jilin},
  title     = {{ASTGI}: Adaptive Spatio-Temporal Graph Interactions for Irregular Multivariate Time Series Forecasting},
  booktitle = {The Fourteenth International Conference on Learning Representations},
  year      = {2026},
  url       = {https://openreview.net/forum?id=Wg9Rx5rjgo}
}

@inproceedings{timecheat,
  author    = {Liu, Jiexi and Cao, Meng and Chen, Songcan},
  title     = {{TimeCHEAT}: A Channel Harmony Strategy for Irregularly Sampled Multivariate Time Series Analysis},
  booktitle = {Proceedings of the AAAI Conference on Artificial Intelligence},
  volume    = {39},
  pages     = {18861--18869},
  doi       = {10.1609/aaai.v39i18.34076},
  year      = {2025},
}

@article{tft,
  author    = {Lim, Bryan and Ar{\i}k, Sercan {\"O}. and Loeff, Nicolas and Pfister, Tomas},
  title     = {Temporal Fusion Transformers for Interpretable Multi-Horizon Time Series Forecasting},
  journal   = {International Journal of Forecasting},
  volume    = {37},
  number    = {4},
  pages     = {1748--1764},
  year      = {2021},
  doi       = {10.1016/j.ijforecast.2021.03.012},
}

@inproceedings{interpolation,
  author    = {Shukla, Satya Narayan and Marlin, Benjamin M.},
  title     = {Interpolation-Prediction Networks for Irregularly Sampled Time Series},
  booktitle = {International Conference on Learning Representations},
  year      = {2019},
  url       = {https://openreview.net/forum?id=r1efr3C9Ym}
}

@inproceedings{sagawa,
  author    = {Sagawa, Shiori and Koh, Pang Wei and Hashimoto, Tatsunori B. and Liang, Percy},
  title     = {Distributionally Robust Neural Networks for Group Shifts: On the Importance of Regularization for Worst-Case Generalization},
  booktitle = {International Conference on Learning Representations},
  year      = {2020},
  url       = {https://openreview.net/forum?id=ryxGuJrFvS}
}

@article{johnson2016mimic,
  author = {Johnson, Alistair E. W. and Pollard, Tom J. and Shen, Lu and Lehman, Li-wei H. and Feng, Mengling and Ghassemi, Mohammad and Moody, Benjamin and Szolovits, Peter and Celi, Leo Anthony and Mark, Roger G.},
  title = {{MIMIC-III}, a freely accessible critical care database},
  journal = {Scientific Data},
  volume = {3},
  pages = {160035},
  year = {2016},
  doi = {10.1038/sdata.2016.35}
}

@inproceedings{debrouwer2019gruode,
  author = {De Brouwer, Edward and Simm, Jaak and Arany, Adam and Moreau, Yves},
  title = {{GRU-ODE-Bayes}: Continuous Modeling of Sporadically-Observed Time Series},
  booktitle = {Advances in Neural Information Processing Systems},
  volume = {32},
  year = {2019},
  url = {https://proceedings.neurips.cc/paper/2019/hash/455cb2657aaa59e32fad80cb0b65b9dc-Abstract.html}
}

@inproceedings{ccm,
  author    = {Chen, Jialin and Lenssen, Jan Eric and Feng, Aosong and Hu, Weihua and Fey, Matthias and Tassiulas, Leandros and Leskovec, Jure and Ying, Rex},
  title     = {From Similarity to Superiority: Channel Clustering for Time Series Forecasting},
  booktitle = {Advances in Neural Information Processing Systems},
  volume    = {37},
  pages     = {130635--130663},
  year      = {2024},
  doi       = {10.52202/079017-4152}
}

@article{nbeatsx,
  author = {Olivares, Kin G. and Challu, Cristian and Marcjasz, Grzegorz and Weron, Rafa{\l} and Dubrawski, Artur},
  title = {Neural basis expansion analysis with exogenous variables: Forecasting electricity prices with {NBEATSx}},
  journal = {International Journal of Forecasting},
  volume = {39},
  number = {2},
  pages = {884--900},
  year = {2023},
  doi = {10.1016/j.ijforecast.2022.03.001}
}

@article{tide,
  author = {Das, Abhimanyu and Kong, Weihao and Leach, Andrew and Mathur, Shaan and Sen, Rajat and Yu, Rose},
  title = {Long-term Forecasting with {TiDE}: Time-series Dense Encoder},
  journal = {Transactions on Machine Learning Research},
  year = {2023},
  url = {https://openreview.net/forum?id=pCbC3aQB5W}
}

@article{grud,
  author = {Che, Zhengping and Purushotham, Sanjay and Cho, Kyunghyun and Sontag, David and Liu, Yan},
  title = {Recurrent Neural Networks for Multivariate Time Series with Missing Values},
  journal = {Scientific Reports},
  volume = {8},
  pages = {6085},
  year = {2018},
  doi = {10.1038/s41598-018-24271-9}
}

@inproceedings{latentode,
  author = {Rubanova, Yulia and Chen, Ricky T. Q. and Duvenaud, David K.},
  title = {Latent Ordinary Differential Equations for Irregularly-Sampled Time Series},
  booktitle = {Advances in Neural Information Processing Systems},
  volume = {32},
  year = {2019},
  url = {https://proceedings.neurips.cc/paper_files/paper/2019/hash/42a6845a557bef704ad8ac9cb4461d43-Abstract.html}
}

@article{wolpert,
  author = {Wolpert, David H.},
  title = {Stacked generalization},
  journal = {Neural Networks},
  volume = {5},
  number = {2},
  pages = {241--259},
  year = {1992},
  doi = {10.1016/S0893-6080(05)80023-1}
}

@article{ridge,
  author = {Hoerl, Arthur E. and Kennard, Robert W.},
  title = {Ridge Regression: Biased Estimation for Nonorthogonal Problems},
  journal = {Technometrics},
  volume = {12},
  number = {1},
  pages = {55--67},
  year = {1970},
  doi = {10.1080/00401706.1970.10488634}
}

@article{efron,
  author = {Efron, B. and Tibshirani, R.},
  title = {Bootstrap Methods for Standard Errors, Confidence Intervals, and Other Measures of Statistical Accuracy},
  journal = {Statistical Science},
  volume = {1},
  number = {1},
  pages = {54--75},
  year = {1986},
  doi = {10.1214/ss/1177013815}
}

@inproceedings{benchvariance,
  author = {Bouthillier, Xavier and Delaunay, Pierre and Bronzi, Mirko and Trofimov, Assya and Nichyporuk, Brennan and Szeto, Justin and Mohammadi Sepahvand, Nazanin and Raff, Edward and Madan, Kanika and Voleti, Vikram and Ebrahimi Kahou, Samira and Michalski, Vincent and Arbel, Tal and Pal, Chris and Varoquaux, Gael and Vincent, Pascal},
  title = {Accounting for Variance in Machine Learning Benchmarks},
  booktitle = {Proceedings of Machine Learning and Systems},
  volume = {3},
  pages = {747--769},
  year = {2021},
  url = {https://proceedings.mlsys.org/paper/2021/hash/0184b0cd3cfb185989f858a1d9f5c1eb-Abstract.html}
}

@inproceedings{ensemble,
  author = {Krogh, Anders and Vedelsby, Jesper},
  title = {Neural Network Ensembles, Cross Validation, and Active Learning},
  booktitle = {Advances in Neural Information Processing Systems},
  volume = {7},
  pages = {231--238},
  year = {1994},
  url = {https://proceedings.neurips.cc/paper/1994/hash/b8c37e33defde51cf91e1e03e51657da-Abstract.html}
}
\bibliographystyle{icml2027}

\clearpage
\appendix
\onecolumn

\section{Supplementary results}
\label{app:results}
\begin{table}[H]
\centering
\caption{Test MAE of the frozen forecaster and the same forecaster with ExoMend. Entries are means $\pm$ sample standard deviations over seeds 2024--2028. Gain is the percentage reduction in the five-seed mean relative to the frozen forecaster. Average gain is the arithmetic mean of the seven forecaster-specific gains within each dataset.}
\label{tab:mae}
\begingroup
\small
\setlength{\tabcolsep}{3.8pt}
\renewcommand{\arraystretch}{1.03}
\begin{tabular}{@{}lrrr@{\hspace{1.5em}}rrr@{}}
\toprule
 & \multicolumn{3}{c}{\textbf{PhysioNet P12}} & \multicolumn{3}{c}{\textbf{MIMIC-III}} \\
\cmidrule(lr){2-4}\cmidrule(l){5-7}
Forecaster & Frozen & + ExoMend & Gain (\%) & Frozen & + ExoMend & Gain (\%) \\
\midrule
ASTGI & $0.32166 \,\pm\, 0.00135$ & $0.32157 \,\pm\, 0.00072$ & 0.03 & $0.37438 \,\pm\, 0.01695$ & $0.35677 \,\pm\, 0.00338$ & 4.70 \\
GraFITi & $0.32256 \,\pm\, 0.00296$ & $0.32188 \,\pm\, 0.00117$ & 0.21 & $0.35036 \,\pm\, 0.00329$ & $0.34755 \,\pm\, 0.00167$ & 0.80 \\
Hi-Patch & $0.32398 \,\pm\, 0.00240$ & $0.32347 \,\pm\, 0.00290$ & 0.16 & $0.35719 \,\pm\, 0.00316$ & $0.35546 \,\pm\, 0.00371$ & 0.48 \\
HyperIMTS & $0.32401 \,\pm\, 0.00158$ & $0.32325 \,\pm\, 0.00100$ & 0.23 & $0.34976 \,\pm\, 0.00368$ & $0.34967 \,\pm\, 0.00329$ & 0.03 \\
TimeCHEAT & $0.33280 \,\pm\, 0.00585$ & $0.32318 \,\pm\, 0.00148$ & 2.89 & $0.39056 \,\pm\, 0.00719$ & $0.36571 \,\pm\, 0.00693$ & 6.36 \\
TimeXer & $0.34857 \,\pm\, 0.00044$ & $0.32761 \,\pm\, 0.00046$ & 6.01 & $0.44287 \,\pm\, 0.00244$ & $0.38604 \,\pm\, 0.00159$ & 12.83 \\
XLinear & $0.32414 \,\pm\, 0.00068$ & $0.32443 \,\pm\, 0.00048$ & -0.09 & $0.43328 \,\pm\, 0.00140$ & $0.38541 \,\pm\, 0.00428$ & 11.05 \\
\addlinespace[2pt]
Average gain &  &  & 1.35 &  &  & 5.18 \\
\midrule
 & \multicolumn{3}{c}{\textbf{HumanActivity}} & \multicolumn{3}{c}{\textbf{USHCN}} \\
\cmidrule(lr){2-4}\cmidrule(l){5-7}
Forecaster & Frozen & + ExoMend & Gain (\%) & Frozen & + ExoMend & Gain (\%) \\
\midrule
ASTGI & $0.40753 \,\pm\, 0.26665$ & $0.28006 \,\pm\, 0.02772$ & 31.28 & $0.39969 \,\pm\, 0.00332$ & $0.39045 \,\pm\, 0.00186$ & 2.31 \\
GraFITi & $0.26783 \,\pm\, 0.00369$ & $0.26427 \,\pm\, 0.00473$ & 1.33 & $0.41678 \,\pm\, 0.00428$ & $0.40612 \,\pm\, 0.00479$ & 2.56 \\
Hi-Patch & $0.28191 \,\pm\, 0.00463$ & $0.27445 \,\pm\, 0.00320$ & 2.65 & $0.38027 \,\pm\, 0.00959$ & $0.37428 \,\pm\, 0.01256$ & 1.58 \\
HyperIMTS & $0.26144 \,\pm\, 0.00418$ & $0.26185 \,\pm\, 0.00444$ & -0.16 & $0.41696 \,\pm\, 0.00554$ & $0.41045 \,\pm\, 0.00416$ & 1.56 \\
TimeCHEAT & $0.40437 \,\pm\, 0.05324$ & $0.31839 \,\pm\, 0.03536$ & 21.26 & $0.48949 \,\pm\, 0.10031$ & $0.42666 \,\pm\, 0.03562$ & 12.84 \\
TimeXer & $0.31860 \,\pm\, 0.00290$ & $0.29367 \,\pm\, 0.00343$ & 7.82 & $0.41776 \,\pm\, 0.02268$ & $0.41267 \,\pm\, 0.02854$ & 1.22 \\
XLinear & $0.29636 \,\pm\, 0.00100$ & $0.28447 \,\pm\, 0.00123$ & 4.01 & $0.42583 \,\pm\, 0.01563$ & $0.40715 \,\pm\, 0.00657$ & 4.39 \\
\addlinespace[2pt]
Average gain &  &  & 9.74 &  &  & 3.78 \\
\bottomrule
\end{tabular}
\endgroup
\end{table}

\begin{table}[H]
\centering\small
\caption{Consistency of ExoMend's test MSE improvement over the frozen backbone. Seed wins compare matched checkpoints. The last column counts pointwise 95\% intervals for the paired MSE difference that lie entirely below zero, using 10,000 resamples of whole test records. All other intervals include zero.}
\label{tab:records}
\begin{tabular}{@{}lrrr@{}}
\toprule
Dataset & Individual seed wins & Pairs winning all five seeds & Intervals below zero\\
\midrule
PhysioNet P12 & 29/35 & 3/7 & 2/7\\
MIMIC-III & 31/35 & 5/7 & 4/7\\
HumanActivity & 32/35 & 5/7 & 3/7\\
USHCN & 33/35 & 6/7 & 2/7\\
\midrule
All four datasets & 125/140 & 19/28 & 11/28\\
\bottomrule
\end{tabular}
\end{table}

\begingroup
\footnotesize
\setlength{\tabcolsep}{4pt}
\setlength{\LTcapwidth}{\textwidth}
\begin{longtable}{@{}llrrrr@{}}
\caption{Test MSE for the four ablations in Table~\ref{tab:ablation}. Each entry is a mean $\pm$ sample standard deviation over the five shared seeds. The corresponding full-model results appear in Table~\ref{tab:mse}.}
\label{tab:ablation-mse}\\
\toprule
Dataset & Forecaster & Core only & Level difference & No support & Absolute risk \\
\endfirsthead
\multicolumn{6}{l}{\emph{Table \thetable\ continued.}}\\
\toprule
Dataset & Forecaster & Core only & Level difference & No support & Absolute risk \\
\midrule
\endhead
\bottomrule\endfoot
\midrule

P12 & ASTGI & $0.21731 \,\pm\, 0.00086$ & $0.21731 \,\pm\, 0.00086$ & $0.21731 \,\pm\, 0.00086$ & $0.21854 \,\pm\, 0.00161$ \\
P12 & GraFITi & $0.21831 \,\pm\, 0.00140$ & $0.21831 \,\pm\, 0.00140$ & $0.21831 \,\pm\, 0.00140$ & $0.21922 \,\pm\, 0.00168$ \\
P12 & Hi-Patch & $0.22187 \,\pm\, 0.00333$ & $0.22187 \,\pm\, 0.00333$ & $0.22187 \,\pm\, 0.00333$ & $0.22547 \,\pm\, 0.00281$ \\
P12 & HyperIMTS & $0.21993 \,\pm\, 0.00183$ & $0.21993 \,\pm\, 0.00183$ & $0.21993 \,\pm\, 0.00183$ & $0.22151 \,\pm\, 0.00109$ \\
P12 & TimeCHEAT & $0.21899 \,\pm\, 0.00210$ & $0.21899 \,\pm\, 0.00210$ & $0.21899 \,\pm\, 0.00210$ & $0.22060 \,\pm\, 0.00110$ \\
P12 & TimeXer & $0.22452 \,\pm\, 0.00064$ & $0.22452 \,\pm\, 0.00064$ & $0.22452 \,\pm\, 0.00064$ & $0.23022 \,\pm\, 0.00077$ \\
P12 & XLinear & $0.22033 \,\pm\, 0.00068$ & $0.22033 \,\pm\, 0.00068$ & $0.22033 \,\pm\, 0.00068$ & $0.22375 \,\pm\, 0.00025$ \\
\midrule

MIMIC-III & ASTGI & $0.32541 \,\pm\, 0.00896$ & $0.32498 \,\pm\, 0.00885$ & $0.32614 \,\pm\, 0.00884$ & $0.32541 \,\pm\, 0.00907$ \\
MIMIC-III & GraFITi & $0.30688 \,\pm\, 0.00216$ & $0.30680 \,\pm\, 0.00222$ & $0.30707 \,\pm\, 0.00211$ & $0.30830 \,\pm\, 0.00272$ \\
MIMIC-III & Hi-Patch & $0.31681 \,\pm\, 0.00341$ & $0.31638 \,\pm\, 0.00343$ & $0.31708 \,\pm\, 0.00315$ & $0.31745 \,\pm\, 0.00399$ \\
MIMIC-III & HyperIMTS & $0.31676 \,\pm\, 0.00677$ & $0.31664 \,\pm\, 0.00682$ & $0.31696 \,\pm\, 0.00685$ & $0.31851 \,\pm\, 0.00727$ \\
MIMIC-III & TimeCHEAT & $0.33867 \,\pm\, 0.00921$ & $0.33822 \,\pm\, 0.00934$ & $0.33915 \,\pm\, 0.00904$ & $0.34093 \,\pm\, 0.01099$ \\
MIMIC-III & TimeXer & $0.41292 \,\pm\, 0.00700$ & $0.41197 \,\pm\, 0.00692$ & $0.41363 \,\pm\, 0.00692$ & $0.44343 \,\pm\, 0.00809$ \\
MIMIC-III & XLinear & $0.41463 \,\pm\, 0.00573$ & $0.41371 \,\pm\, 0.00572$ & $0.41490 \,\pm\, 0.00581$ & $0.44584 \,\pm\, 0.00958$ \\
\midrule

HumanActivity & ASTGI & $0.20514 \,\pm\, 0.02181$ & $0.20514 \,\pm\, 0.02181$ & $0.20514 \,\pm\, 0.02181$ & $0.20583 \,\pm\, 0.02080$ \\
HumanActivity & GraFITi & $0.18584 \,\pm\, 0.00827$ & $0.18584 \,\pm\, 0.00827$ & $0.18584 \,\pm\, 0.00827$ & $0.18608 \,\pm\, 0.00808$ \\
HumanActivity & Hi-Patch & $0.20280 \,\pm\, 0.00358$ & $0.20280 \,\pm\, 0.00358$ & $0.20280 \,\pm\, 0.00358$ & $0.20353 \,\pm\, 0.00342$ \\
HumanActivity & HyperIMTS & $0.17874 \,\pm\, 0.00580$ & $0.17874 \,\pm\, 0.00580$ & $0.17874 \,\pm\, 0.00580$ & $0.17910 \,\pm\, 0.00563$ \\
HumanActivity & TimeCHEAT & $0.23547 \,\pm\, 0.03415$ & $0.23547 \,\pm\, 0.03415$ & $0.23547 \,\pm\, 0.03415$ & $0.23411 \,\pm\, 0.03209$ \\
HumanActivity & TimeXer & $0.22734 \,\pm\, 0.00581$ & $0.22734 \,\pm\, 0.00581$ & $0.22734 \,\pm\, 0.00581$ & $0.22688 \,\pm\, 0.00546$ \\
HumanActivity & XLinear & $0.21577 \,\pm\, 0.00121$ & $0.21577 \,\pm\, 0.00121$ & $0.21577 \,\pm\, 0.00121$ & $0.21610 \,\pm\, 0.00133$ \\
\midrule

USHCN & ASTGI & $0.23043 \,\pm\, 0.00396$ & $0.22867 \,\pm\, 0.00376$ & $0.23043 \,\pm\, 0.00396$ & $0.22754 \,\pm\, 0.00379$ \\
USHCN & GraFITi & $0.24450 \,\pm\, 0.00357$ & $0.24352 \,\pm\, 0.00380$ & $0.24304 \,\pm\, 0.00415$ & $0.24319 \,\pm\, 0.00394$ \\
USHCN & Hi-Patch & $0.22761 \,\pm\, 0.01614$ & $0.22558 \,\pm\, 0.01649$ & $0.22761 \,\pm\, 0.01614$ & $0.22383 \,\pm\, 0.01523$ \\
USHCN & HyperIMTS & $0.24739 \,\pm\, 0.00374$ & $0.24579 \,\pm\, 0.00369$ & $0.24494 \,\pm\, 0.00371$ & $0.24613 \,\pm\, 0.00375$ \\
USHCN & TimeCHEAT & $0.28130 \,\pm\, 0.05339$ & $0.28238 \,\pm\, 0.05262$ & $0.28174 \,\pm\, 0.05375$ & $0.28351 \,\pm\, 0.05248$ \\
USHCN & TimeXer & $0.26432 \,\pm\, 0.02696$ & $0.25677 \,\pm\, 0.02594$ & $0.25781 \,\pm\, 0.02618$ & $0.25700 \,\pm\, 0.02626$ \\
USHCN & XLinear & $0.25649 \,\pm\, 0.00578$ & $0.25447 \,\pm\, 0.00687$ & $0.25374 \,\pm\, 0.00655$ & $0.25578 \,\pm\, 0.00651$ \\
\end{longtable}
\endgroup

\section{Regularization settings by forecaster}
\label{app:penalties}
\begin{table}[H]
\centering\small
\caption{Core sensitivity with the update off. Each cell gives the average percentage increase in validation MSE relative to each forecaster's best penalty. Parentheses count forecasters selecting that value.}
\label{tab:core-sensitivity}
\begin{tabular}{lrrr}
\toprule
Dataset & $\lambda_c=0.01$ & $\lambda_c=0.1$ & $\lambda_c=1$\\
\midrule
P12 & 0.041 (5) & 0.087 (2) & 0.439 (0)\\
MIMIC-III & 0.368 (2) & 0.228 (2) & 1.327 (3)\\
HumanActivity & 2.494 (1) & 1.852 (0) & 0.958 (6)\\
USHCN & 0.196 (5) & 2.812 (2) & 5.598 (0)\\
\bottomrule
\end{tabular}
\end{table}

\begin{table}[H]
\centering\small
\caption{Core and update penalties selected on validation data and shared across seeds. Off disables the recent-level update.}
\label{tab:selected-penalties}
\setlength{\tabcolsep}{7pt}
\begin{tabular}{@{}l*{4}{rr}@{}}
\toprule
& \multicolumn{2}{c}{PhysioNet P12} & \multicolumn{2}{c}{MIMIC-III} & \multicolumn{2}{c}{HumanActivity} & \multicolumn{2}{c}{USHCN} \\
\cmidrule(lr){2-3}\cmidrule(lr){4-5}\cmidrule(lr){6-7}\cmidrule(l){8-9}
Forecaster & $\lambda_c$ & $\lambda_u$ & $\lambda_c$ & $\lambda_u$ & $\lambda_c$ & $\lambda_u$ & $\lambda_c$ & $\lambda_u$ \\
\midrule
ASTGI & 0.01 & Off & 0.1 & 0.1 & 1 & Off & 0.01 & Off \\
GraFITi & 0.01 & Off & 1 & 0.1 & 1 & Off & 0.1 & 0.01 \\
Hi-Patch & 0.1 & Off & 1 & 0.1 & 1 & Off & 0.01 & 0.01 \\
HyperIMTS & 0.01 & Off & 1 & 0.1 & 1 & Off & 0.1 & 0.01 \\
TimeCHEAT & 0.01 & Off & 0.1 & 0.1 & 0.01 & Off & 0.01 & 0.1 \\
TimeXer & 0.1 & Off & 0.01 & 1 & 1 & Off & 0.01 & 0.01 \\
XLinear & 0.01 & Off & 0.01 & 0.1 & 1 & Off & 0.01 & 0.01 \\
\bottomrule
\end{tabular}
\end{table}

\paragraph{Core penalty.}
On MIMIC-III, fixing \(\lambda_c=0.1\) for every forecaster raises validation MSE by 0.228\% on average, the smallest increase on the grid. Only ASTGI and TimeCHEAT select it. For TimeXer and XLinear, moving from \(0.01\) to \(1\) increases validation MSE by 4.59\% and 4.24\%, respectively. On HumanActivity six forecasters select \(1\), but that setting costs TimeCHEAT 6.70\% relative to its selected value of \(0.01\).

\paragraph{Recent-level penalty.}
On MIMIC-III, TimeXer gains 0.021\% over the core at \(\lambda_u=1\) and 0.012\% at \(0.1\). The other six forecasters select \(0.1\). On USHCN, TimeCHEAT gains 0.105\% at \(0.1\) and 0.084\% at \(0.01\). ASTGI selects off because every active setting raises its validation MSE. The average curve in Figure~\ref{fig:sensitivity} thus describes a dataset-level trend, while each forecaster selects its own validation optimum.

\clearpage
\section{Controls on the adapter inputs}\label{app:restricted}
The two controls use the same frozen multivariate checkpoint. Fitting the forecast and a constant requires two coefficients. Including all target features requires seven. Both minimize Eq.~\eqref{eq:exo-group} with their restricted feature sets and the original query groups. Fitting three penalties for each of two controls across 28 pairs and five seeds gives 840 training fits. Within each pair and control we select one penalty by mean validation MSE across seeds. Table~\ref{tab:restricted} summarizes the 280 corresponding test scores. Against the target-history control, the full adapter improves MAE in 10 of 28 pairs, with a mean relative increase of 0.07\% in MAE across all pairs.
\begin{table}[H]\centering
\caption{Test errors of the two restricted readouts. Entries are means \(\pm\) sample standard deviations across the five matched seeds. Tables~\ref{tab:mse} and~\ref{tab:mae} report the corresponding frozen and full-adapter errors.}
\label{tab:restricted}
\small
\begin{tabular}{@{}lrrrr@{}}
\toprule
& \multicolumn{2}{c}{MSE} & \multicolumn{2}{c}{MAE}\\
\cmidrule(lr){2-3}\cmidrule(l){4-5}
Forecaster & Forecast only & Target history & Forecast only & Target history\\
\midrule\multicolumn{5}{@{}l}{\textbf{P12}}\\
ASTGI & $0.21820 \pm 0.00167$ & $0.21761 \pm 0.00144$ & $0.32134 \pm 0.00086$ & $0.32117 \pm 0.00094$\\
GraFITi & $0.21809 \pm 0.00124$ & $0.21748 \pm 0.00125$ & $0.32193 \pm 0.00127$ & $0.32106 \pm 0.00119$\\
Hi-Patch & $0.22250 \pm 0.00184$ & $0.22126 \pm 0.00339$ & $0.32284 \pm 0.00133$ & $0.32245 \pm 0.00292$\\
HyperIMTS & $0.22143 \pm 0.00205$ & $0.21958 \pm 0.00220$ & $0.32441 \pm 0.00162$ & $0.32280 \pm 0.00123$\\
TimeCHEAT & $0.22661 \pm 0.00485$ & $0.21787 \pm 0.00206$ & $0.32931 \pm 0.00568$ & $0.32157 \pm 0.00152$\\
TimeXer & $0.25207 \pm 0.00105$ & $0.22406 \pm 0.00065$ & $0.34883 \pm 0.00081$ & $0.32691 \pm 0.00049$\\
XLinear & $0.22082 \pm 0.00057$ & $0.21983 \pm 0.00075$ & $0.32447 \pm 0.00053$ & $0.32332 \pm 0.00053$\\
\midrule\multicolumn{5}{@{}l}{\textbf{MIMIC-III}}\\
ASTGI & $0.35082 \pm 0.02924$ & $0.32695 \pm 0.00982$ & $0.37485 \pm 0.01826$ & $0.35887 \pm 0.00563$\\
GraFITi & $0.30799 \pm 0.00324$ & $0.30886 \pm 0.00177$ & $0.34928 \pm 0.00265$ & $0.34954 \pm 0.00269$\\
Hi-Patch & $0.31809 \pm 0.00367$ & $0.31818 \pm 0.00352$ & $0.35779 \pm 0.00254$ & $0.35756 \pm 0.00286$\\
HyperIMTS & $0.31804 \pm 0.00661$ & $0.31795 \pm 0.00641$ & $0.35045 \pm 0.00318$ & $0.35023 \pm 0.00326$\\
TimeCHEAT & $0.37063 \pm 0.00719$ & $0.34116 \pm 0.01006$ & $0.39067 \pm 0.00581$ & $0.36871 \pm 0.00649$\\
TimeXer & $0.41648 \pm 0.00758$ & $0.40875 \pm 0.00738$ & $0.39414 \pm 0.00136$ & $0.38425 \pm 0.00160$\\
XLinear & $0.41959 \pm 0.00386$ & $0.41029 \pm 0.00512$ & $0.38976 \pm 0.00187$ & $0.38351 \pm 0.00350$\\
\midrule\multicolumn{5}{@{}l}{\textbf{HumanActivity}}\\
ASTGI & $0.38072 \pm 0.39900$ & $0.20922 \pm 0.02624$ & $0.39962 \pm 0.27080$ & $0.28264 \pm 0.03392$\\
GraFITi & $0.18419 \pm 0.00804$ & $0.18454 \pm 0.00819$ & $0.26424 \pm 0.00350$ & $0.26485 \pm 0.00426$\\
Hi-Patch & $0.20471 \pm 0.00658$ & $0.20357 \pm 0.00458$ & $0.27809 \pm 0.00512$ & $0.27399 \pm 0.00311$\\
HyperIMTS & $0.17831 \pm 0.00523$ & $0.17911 \pm 0.00659$ & $0.26091 \pm 0.00414$ & $0.26416 \pm 0.00463$\\
TimeCHEAT & $0.32853 \pm 0.06241$ & $0.24636 \pm 0.03962$ & $0.39777 \pm 0.05057$ & $0.32438 \pm 0.04049$\\
TimeXer & $0.25511 \pm 0.00609$ & $0.22887 \pm 0.00601$ & $0.31831 \pm 0.00294$ & $0.29367 \pm 0.00359$\\
XLinear & $0.22651 \pm 0.00123$ & $0.21666 \pm 0.00119$ & $0.29674 \pm 0.00105$ & $0.28324 \pm 0.00137$\\
\midrule\multicolumn{5}{@{}l}{\textbf{USHCN}}\\
ASTGI & $0.23837 \pm 0.00441$ & $0.22703 \pm 0.00384$ & $0.39677 \pm 0.00205$ & $0.38840 \pm 0.00200$\\
GraFITi & $0.25048 \pm 0.00290$ & $0.24000 \pm 0.00338$ & $0.41403 \pm 0.00419$ & $0.40199 \pm 0.00394$\\
Hi-Patch & $0.23259 \pm 0.01343$ & $0.22160 \pm 0.01352$ & $0.38028 \pm 0.01001$ & $0.37366 \pm 0.00956$\\
HyperIMTS & $0.25161 \pm 0.00411$ & $0.24379 \pm 0.00282$ & $0.41513 \pm 0.00553$ & $0.40719 \pm 0.00278$\\
TimeCHEAT & $0.35908 \pm 0.11503$ & $0.28953 \pm 0.05934$ & $0.48706 \pm 0.09245$ & $0.43082 \pm 0.03990$\\
TimeXer & $0.26538 \pm 0.02049$ & $0.25714 \pm 0.02338$ & $0.41647 \pm 0.02442$ & $0.40879 \pm 0.02653$\\
XLinear & $0.28343 \pm 0.01671$ & $0.24943 \pm 0.00619$ & $0.42354 \pm 0.01429$ & $0.39738 \pm 0.00567$\\
\bottomrule
\end{tabular}
\end{table}

\clearpage
\section{Uncertainty by observation group}
\label{app:histories-ci}
For each group in Table~\ref{tab:histories}, we resample whole test windows 10,000 times within the dataset. Frozen and adapted forecasts for all seven forecasters and five seeds use the same draws. Within each draw, we recompute the MSE reduction for each forecaster on queries in the group and average the seven reductions. The endpoints are the 2.5th and 97.5th percentiles across draws containing at least one query from that group. These are pointwise intervals. Ten of the 15 exclude zero. On USHCN, the long-gap, low-coverage group has an estimated gain of 17.76\%, with an interval of [3.50\%, 46.26\%] based on 9,994 nonempty draws.

\begin{table}[H]
\centering
\caption{Average test MSE reduction (\%) and pointwise 95\% paired bootstrap confidence intervals by observation group. The query count is the denominator for MSE. A window can contribute queries to more than one group. The final column counts bootstrap draws that contain at least one query in that group. P12 has no short-gap, high-coverage test queries.}
\label{tab:histories-ci}
\small
\begin{tabular}{@{}lllrrrrr@{}}
\toprule
Dataset & Target gap & Coverage & Queries & Windows & Avg.\ gain (\%) & 95\% CI (\%) & Valid draws\\
\midrule
P12 & Short & Low & 2,075 & 1,089 & 2.73 & $[1.36, 4.11]$ & 10,000\\
 & Long & Low & 1,271 & 1,119 & 2.39 & $[1.41, 3.38]$ & 10,000\\
 & Long & High & 79 & 29 & 4.46 & $[-2.14, 8.47]$ & 10,000\\
\midrule
MIMIC-III & Short & Low & 407 & 252 & 8.36 & $[3.86, 14.98]$ & 10,000\\
 & Long & Low & 219 & 192 & 9.36 & $[4.06, 14.25]$ & 10,000\\
 & Short & High & 149 & 134 & 4.69 & $[-3.47, 9.39]$ & 10,000\\
 & Long & High & 312 & 261 & 12.26 & $[8.12, 16.37]$ & 10,000\\
\midrule
HumanActivity & Short & Low & 195 & 150 & 9.10 & $[0.53, 17.31]$ & 10,000\\
 & Long & Low & 112 & 96 & 9.08 & $[1.40, 20.40]$ & 10,000\\
 & Short & High & 137 & 124 & 21.85 & $[12.72, 29.84]$ & 10,000\\
 & Long & High & 188 & 146 & 15.21 & $[8.56, 22.36]$ & 10,000\\
\midrule
USHCN & Short & Low & 36 & 29 & 2.79 & $[-4.73, 9.58]$ & 10,000\\
 & Long & Low & 8 & 7 & 17.76 & $[3.50, 46.26]$ & 9,994\\
 & Short & High & 7 & 4 & 13.05 & $[-3.19, 15.96]$ & 9,835\\
 & Long & High & 20 & 18 & 8.07 & $[-1.22, 16.19]$ & 10,000\\
\bottomrule
\end{tabular}
\end{table}

\end{document}